\pdfoutput=1
\documentclass[10pt,twocolumn,letterpaper]{article}

\usepackage[pagenumbers]{cvpr}

\usepackage{microtype}

\DeclareMathOperator*{\argmax}{arg\,max}

\usepackage{multirow}
\usepackage{makecell}
\usepackage{colortbl}
\usepackage{algorithm}
\usepackage{algpseudocode}

\newcommand{\method}{LiveDraft\xspace}
\newcommand{\hold}{\textsc{Hold}\xspace}
\newcommand{\revise}{\textsc{Revise}\xspace}
\newcommand{\commit}{\textsc{Commit}\xspace}

\definecolor{ldGreen}{RGB}{0,158,115}

\makeatletter
\newcommand{\cellcolorL}[1]{\cellcolor{#1}\g@addto@macro\CT@cell@color{\@tempdimb\z@}}
\newcommand{\cellcolorR}[1]{\cellcolor{#1}\g@addto@macro\CT@cell@color{\@tempdimc\z@}}
\makeatother

\newcommand{\cH}{\mathcal{H}}
\newcommand{\cY}{\mathcal{Y}}
\newcommand{\LCP}{\operatorname{LCP}}
\newcommand{\PPL}{\operatorname{PPL}}

\AtEndPreamble{%
  \crefname{algorithm}{Alg.}{Algs.}
  \Crefname{algorithm}{Algorithm}{Algorithms}
  \crefname{figure}{Fig.}{Figs.}
  \Crefname{figure}{Figure}{Figures}
  \crefname{equation}{Eq.}{Eqs.}
}

\definecolor{cvprblue}{rgb}{0.21,0.49,0.74}
\usepackage[pagebackref,breaklinks,colorlinks,allcolors=cvprblue,hyperfootnotes=false]{hyperref}

\title{\method: Speculative Revision for Streaming Vision-Language Inference}

\author{%
Pengan Chen$^{*}$\quad
Kaisheng Zheng$^{*}$\quad
Liang Hong\quad
Lixia Yi\quad
Jiayi Li\quad
Ziqian Lin\\
Xinyuan Liu\quad
Jiyue Jiang\quad
Yu Li$^{\dagger}$\quad
Zhanqiu Zhang$^{\dagger}$\quad
Yiwen Guo$^{\dagger}$\\[0.6em]
{\normalsize The Chinese University of Hong Kong\qquad
Fudan University\qquad
Carnegie Mellon University\qquad
LIGHTSPEED}
}

\begin{document}

\twocolumn[{%
\renewcommand\twocolumn[1][]{#1}%
\maketitle
\begin{center}
  \captionsetup{type=figure}
  \includegraphics[width=\textwidth]{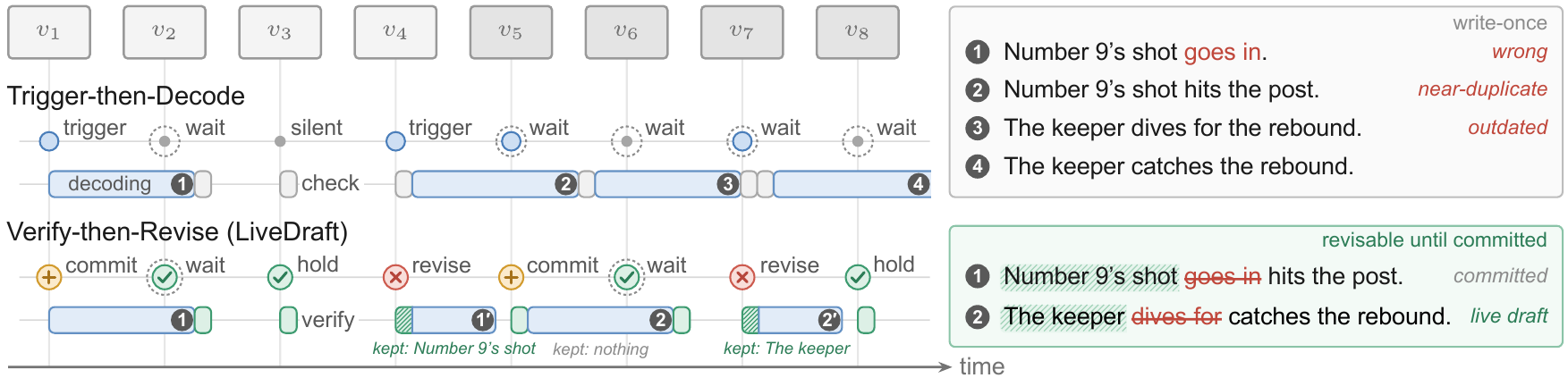}
  \captionof{figure}{\textbf{Trigger-then-decode versus verify-then-revise.}
  Trigger-then-decode (top) decodes every response from scratch, and its write-once output accumulates wrong, near-duplicate, and outdated lines.
  \method (bottom) verifies its live draft against each frame in a single parallel pass and regenerates it only when a frame refutes it.}
  \label{fig:teaser}
\end{center}
}]

{\renewcommand{\thefootnote}{}\footnotetext{$^{*}$Equal contribution.\quad $^{\dagger}$Corresponding authors.}}

\begin{abstract}
Vision-language models (VLMs) are widely deployed on continuous visual streams for live video commentary, proactive assistance, and real-time control in dynamic graphical interfaces and games.
Existing streaming VLMs perceive sequentially and write once: the trigger-then-decode loop decodes every update from scratch; each update costs a full serial decoding pass, and premature or redundant outputs accumulate.
We introduce \textbf{\method}, a training-free inference framework that reformulates streaming vision-language inference as speculative revision through a verify-then-revise loop.
\method keeps its current output as a revisable live draft, verifies it against each new observation in a single parallel forward pass, and regenerates it only when new evidence refutes it.
Token-level verification detects localized refutations, self-speculative regeneration reuses the still-valid prefix as proposals accepted in parallel, and agreement-gated revision either revises the draft in place or commits it.
Across three VLM backbones on streaming video commentary, \method achieves a 2.7--4.4$\times$ speed-up over a state-of-the-art streaming baseline at matched event coverage while improving accuracy, completeness, fluency, conciseness, and consistency.
On interactive streaming agents, \method reduces per-task inference time by 48--56\% for GUI agents and increases the interaction frame rate of real-time game agents by 1.86$\times$ with higher task success.
Code is available at {\normalfont\small\url{https://github.com/cpa2001/LiveDraft}}.
\end{abstract}

\section{Introduction}
\label{sec:intro}

Deploying vision-language models (VLMs) in the open world requires continuous perception and interaction over visual streams, ranging from live video commentary~\cite{chen2024videollmonline,chen2025livecc,yang2025livestar} and proactive assistance~\cite{qian2025dispider,wang2025streambridge} to real-time action generation in dynamic interfaces and games~\cite{hong2024cogagent,qin2025uitars,yao2026livingscreen,ouyang2026gameworld}.
In each of these scenarios, the model must keep its descriptions or actions aligned with an evolving scene, which demands both low latency and temporal coherence.

Recent advances in streaming VLMs have primarily focused on two problems: determining \emph{when to respond} via learned gates, special tokens, or likelihood-based triggers~\cite{chen2024videollmonline,wang2025mmduet,yang2025livestar,qian2025dispider,ding2025streammind}, and deciding \emph{what to retain} through memory hierarchies, visual token pruning, and KV-cache compression~\cite{zhang2025flashvstream,yao2025timechatonline,di2025rekv,zhang2026hermes,yang2026livestarpro}.
Despite these advances, existing systems perceive continuously but write once: they share a \emph{trigger-then-decode} loop (\cref{fig:teaser}) in which every trigger decodes a complete response from scratch and every response is final once emitted.
Decoding from scratch makes every update a full serial pass: in a representative streaming runtime, a triggered frame takes 13--23$\times$ as long as a silent frame (\cref{sec:supp-repro}).
Writing once leaves in the output every statement or action plan that later frames contradict, alongside its correction.
Both costs grow with responsiveness: lowering the trigger threshold to capture more events multiplies serial decoding and floods the output with premature, near-duplicate, and outdated lines.

We argue that the output should instead remain open to new evidence: in temporal streaming inference, every output is followed by observations that can verify it and, once it no longer holds, revise it.
Such an output is best viewed as a hypothesis about a scene that is still unfolding, much as perception itself has been described as hypothesis testing~\cite{gregory1980perceptions}.
Two properties make this practical.
First, visual streams are temporally continuous: a scene change typically contradicts only part of the current output, such as an action verb or an object state.
Second, autoregressive models verify far faster than they generate: writing an $n$-token sequence takes $n$ serial forward passes, whereas checking whether it still holds under a new frame takes a single parallel pass via teacher forcing.
We therefore formulate streaming vision-language inference as \emph{speculative revision}, which keeps the current output as a revisable \emph{live draft} that is verified in parallel and regenerated only when refuted.

We realize speculative revision in \textbf{\method}, a training-free inference framework whose verify-then-revise loop (\cref{fig:teaser}) serves streaming commentary and interactive agents alike.
Each step of the loop combines three operations.
First, \emph{token-level verification} scores the live draft in one parallel pass and refutes it as soon as any of its tokens becomes much less plausible.
Second, \emph{self-speculative regeneration} takes the refuted draft and earlier outputs as free proposals, accepting the still-valid prefix and recurring phrases in parallel and decoding serially only where the new draft diverges.
Third, \emph{agreement-gated revision} decides whether the regenerated draft still describes the same event or begins a new one.

Speculative revision changes how the cost of streaming inference scales.
Every observation costs one parallel verification, and serial decoding is spent only on refutations.
\method needs only token likelihoods and a cached context: it requires no training and applies to any autoregressive VLM.
It applies unchanged to agents, whose live draft is a pending action that each observation verifies.

We evaluate \method across streaming video commentary (OmniStar-RNG~\cite{yang2025livestar} and LiveSports-3K~\cite{chen2025livecc}) and real-time interactive agents (LivingScreen~\cite{yao2026livingscreen} and GameWorld~\cite{ouyang2026gameworld}).
On OmniStar-RNG at matched event coverage, \method runs 2.7--4.4$\times$ faster than the official LiveStarPro runtime~\cite{yang2026livestarpro} across three backbones.
It also improves all five judged dimensions of commentary quality, including completeness, while cutting timing redundancy by up to 38\%.
\method further raises the win rate against GPT-4o commentary on LiveSports-3K for all four backbones, cuts the inference time of GUI agents by 48--56\%, and speeds up real-time game agents by 1.86$\times$ with higher task success.
This paper makes the following contributions:
\begin{itemize}[leftmargin=*,itemsep=1pt,topsep=2pt]
  \item \textbf{Speculative Revision Paradigm:} We identify the write-once premise of trigger-then-decode as a shared limitation of streaming VLMs and reformulate streaming inference as speculative revision, which keeps the output revisable and regenerates a refuted draft by reusing its still-valid tokens.
  \item \textbf{\method Framework:} We develop a training-free framework that unifies token-level verification, self-speculative regeneration, and agreement-gated revision in a single loop, with regeneration identical to greedy decoding and no draft model or fine-tuning.
  \item \textbf{Unified Evaluation:} Under a matched-coverage protocol, \method makes streaming commentary faster and better on every backbone and accelerates real-time GUI and game agents while preserving task success.
\end{itemize}

\section{Related Work}
\label{sec:related}

\paragraph{Streaming video understanding and agents.}
Video understanding has progressed from offline captioning of complete clips~\cite{krishna2017dense} to online perception as frames arrive~\cite{zhou2024streaming,rao2024matchtime,chen2025livecc}.
Streaming video LLMs are trained with per-frame response supervision~\cite{chen2024videollmonline}, interleaved video--text sequences~\cite{wang2025mmduet}, or aligned speech transcripts~\cite{chen2025livecc}.
They decide when to speak via special tokens~\cite{chen2024videollmonline}, auxiliary decision modules~\cite{qian2025dispider,wang2025streambridge,ding2025streammind}, or perplexity-based verification of the latest response~\cite{yang2025livestar}.
To bound computation over long streams, prior work introduces hierarchical memory~\cite{zhang2025flashvstream,yang2026livestarpro,wang2026thinkwhilewatching}, visual token pruning~\cite{wu2024videollmmod,yao2025timechatonline,tang2026surge}, KV-cache retrieval and compression~\cite{di2025rekv,chen2026streamkv,zhang2026hermes,xu2026streamingvlm}, and asynchronous perception--generation schedules~\cite{tan2026vicostream,yang2026dontpause}.
Recent benchmarks evaluate online video QA~\cite{niu2025ovobench,lin2024streamingbench}, streaming assistant timeliness~\cite{vasu2026vsasbench}, and interactive agents operating in dynamic interfaces~\cite{yao2026livingscreen} and real-time games~\cite{ouyang2026gameworld}.
In these systems, outputs are write-once.
\method is complementary to their memory and compression designs and replaces write-once decoding with speculative revision.

\paragraph{Incremental generation with revision.}
Simultaneous translation and streaming speech recognition trade latency against accuracy by either committing tokens monotonically~\cite{ma2019stacl,gu2017learning,machacek2023whisper} or re-translating earlier hypotheses as the source grows~\cite{niehues2016dynamic,arivazhagan2020retranslation,zeng2025ssbd,ren2026rescue}.
In language modeling, full-duplex and streaming architectures update internal states over partial inputs~\cite{chen2024livemind,tong2026streamingthinker,su2026multistream,defossez2024moshi}, while iterative refinement methods condition subsequent generations on prior attempts~\cite{madaan2023selfrefine,shinn2023reflexion}.
For video, parallel streaming lets a model perceive new frames while it generates~\cite{lin2026speakwhilewatching}, and recent full-duplex models listen, watch, and speak at the same time~\cite{cui2026minicpmo45,bytedance2026seedrealtime,google2026geminiliveduplex,openai2026gptlive}.
In computer use, Skydive keeps watching the screen while its actions run~\cite{openai2026skydive}.
Yet the 13 systems tested in AV-DuplexBench react far less reliably to visual than to audio cues while speaking~\cite{chen2026avduplexbench}.
A complementary question is whether the output already produced still holds when the scene changes.
\method brings hypothesis revision to visual streams: token-level verification decides when a draft is regenerated, and agreement-gated revision determines whether the regenerated draft replaces it.

\paragraph{Speculative decoding.}
Speculative decoding accelerates autoregressive generation by proposing candidate token spans and verifying them in parallel with the target model~\cite{stern2018blockwise,leviathan2023fast,chen2023accelerating,xia2024unlocking}.
Proposals come from small draft models~\cite{leviathan2023fast,miao2024specinfer}, parallel decoding heads~\cite{cai2024medusa,li2024eagle}, the target model itself through layer skipping or Jacobi iteration~\cite{zhang2024draft,fu2024lookahead}, or lookup in the context~\cite{saxena2023prompt,yang2023inference,he2024rest}.
Recent multimodal variants reduce draft-side visual tokens for single-turn offline generation~\cite{gagrani2024speculative,kang2025vispec,ji2025specvlm,lv2026hippo,ji2026see,kong2026parallelvlm}.
\method applies the draft-and-verify principle at two time scales: across frames, every observation verifies the live draft, and across tokens, self-speculative regeneration draws its proposals from the refuted draft and the history, with no auxiliary draft model.

\paragraph{Likelihood-based verification.}
Token log-likelihoods are widely used to assess factual support~\cite{kadavath2022language,manakul2023selfcheckgpt} and to detect visually ungrounded tokens via contrastive conditioning~\cite{leng2024mitigating}.
\method contrasts the token log-likelihoods of its live draft across visual contexts separated in time.
Its max test follows the classical result that maximum statistics detect sparse signals more reliably than averages~\cite{donoho2004higher}, and its generation-time reference follows sequential change-point detection~\cite{page1954continuous}.

\section{\method}
\label{sec:method}

\begin{figure*}[t]
  \centering
  \includegraphics[width=\textwidth]{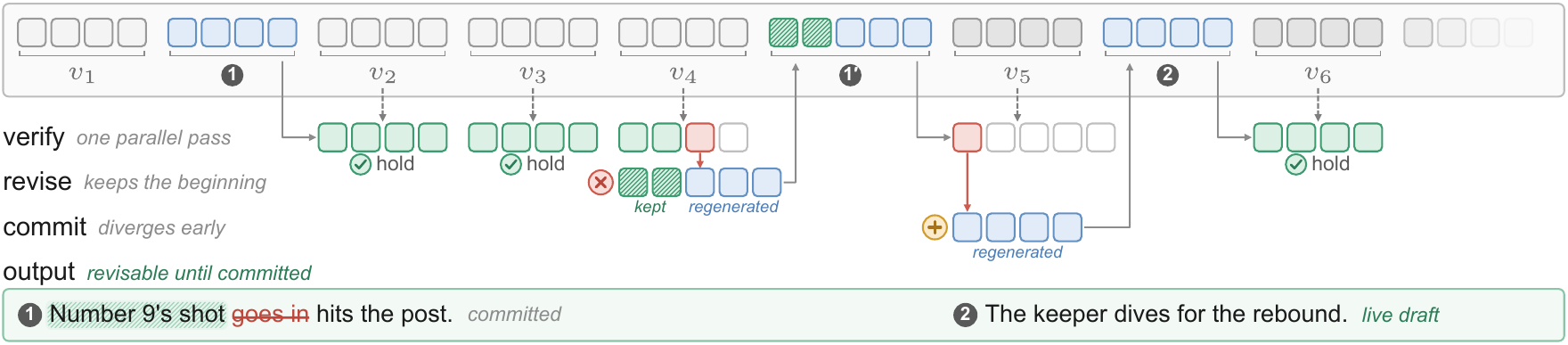}
  \vspace{-1.4em}
  \caption{\textbf{Overview of \method.}
  The top row shows the frames and drafts in the order they enter the model.
  At each frame, a single parallel pass verifies the live draft, which holds at $v_2$, $v_3$, and $v_6$.
  At $v_4$, a single token is refuted (red), self-speculative regeneration keeps the valid prefix (hatched) and regenerates the rest, and line~1 is revised in place.
  At $v_5$, the regenerated draft shares no prefix with line~1: line~1 is committed and line~2 opens.
  }
  \label{fig:method}
\end{figure*}

\method keeps a live draft, verifies it at every observation, and regenerates it only when it is refuted (\cref{fig:method}).
\Cref{sec:setup} defines its state, and \cref{sec:verify,sec:spec,sec:revise} detail token-level verification, self-speculative regeneration, and agreement-gated revision.
\Cref{sec:loop,sec:cost,sec:apps} assemble them into a loop, analyze its cost, and apply it to agents.

\subsection{Live Drafts}
\label{sec:setup}

\paragraph{Generation versus verification.}
Given a multimodal context $X$, an autoregressive VLM $p_\theta$ models the probability of a token sequence $y=(y_1,\ldots,y_n)$ as
\begin{equation}
  p_\theta(y\mid X)=\prod_{i=1}^{n}p_\theta(y_i\mid X,y_{<i}).
  \label{eq:ar}
\end{equation}
Greedy decoding generates $y$ sequentially via $y_i=\argmax_w p_\theta(w\mid X,y_{<i})$, requiring $n$ serial forward passes.
By contrast, scoring an existing sequence $y$ under teacher forcing evaluates all $n$ conditional factors in \cref{eq:ar} in a single parallel forward pass.
\method exploits this asymmetry: it verifies its output against every frame in parallel and generates only when verification fails.

\paragraph{History and output.}
Observations $v_1,v_2,\ldots$ (such as video frames or interface screenshots) arrive at frame rate $f$.
At step $t$, \method maintains a \emph{live draft} $y$, generated at an earlier step $t_0<t$, together with a history and an output.
The \emph{output} $\cY_t$ is what \method delivers, a commentary to the user or a sequence of actions to the environment, and consists of committed entries followed by the live draft $y$.
At each step, \method makes a decision $a_t\in\{\hold,\revise,\commit\}$ and updates the output as
\begin{equation}
  \cY_t=
  \begin{cases}
    \cY_{t-1}, & a_t\!=\!\hold,\\
    \cY_{t-1}\ \text{with $y$ replaced by $y'$}, & a_t\!=\!\revise,\\
    \cY_{t-1}\oplus y', & a_t\!=\!\commit,
  \end{cases}
  \label{eq:transcript}
\end{equation}
where $y'$ is the regenerated draft (\cref{sec:spec}), $\oplus$ denotes concatenation, \revise replaces the live draft in place, and \commit finalizes $y$ and appends $y'$ as the new live draft.
The \emph{history} $\cH_t$ is the sequence on which the model conditions.
It interleaves the observations with the entries of $\cY_t$, and because every revision is applied to it as well, later drafts are conditioned on the corrected output.
The model input $X_t$ is constructed from $\cH_t$ and its frame timestamps using the backbone's chat template.

\subsection{Token-Level Verification}
\label{sec:verify}

Given the state $(\cH_t,\cY_t,y)$, the first operation upon observation $v_t$ verifies whether the stream still supports the live draft $y$.
Let $s_i(t)=-\log p_\theta(y_i\mid X_t,y_{<i})$ denote the surprisal of token $y_i$ at step $t$.
When $y$ is generated at step $t_0$, \method records the \emph{reference surprisal} of each non-special token under the generation context $X_{t_0}$:
\begin{equation}
  s_i^0=s_i(t_0)=-\log p_\theta(y_i\mid X_{t_0},y_{<i}).
  \label{eq:birth}
\end{equation}
At every later step $t>t_0$, \method scores $y$ under the updated context $X_t$ in one parallel pass and computes the surprisal increase of each token:
\begin{equation}
  \begin{aligned}
    r_i(t)&=s_i(t)-s_i^0\\
          &=\log\frac{p_\theta(y_i\mid X_{t_0},y_{<i})}{p_\theta(y_i\mid X_t,y_{<i})}.
  \end{aligned}
  \label{eq:ratio}
\end{equation}
Here $r_i(t)$ is the log-likelihood ratio of token $y_i$ between the generation context and the current one, and it turns positive when new evidence makes the token less plausible.
Subtracting $s_i^0$ calibrates every token against its own plausibility at generation time.

To aggregate token-level increases across the draft, let $G_k(t)=\frac1k\sum_{j=1}^{k}r_{(j)}(t)$ denote the mean of the $k$ largest increases, where $r_{(1)}(t)\ge\cdots\ge r_{(n)}(t)$.
\method uses the maximum (${k=1}$) and declares the draft refuted as soon as this maximum exceeds a threshold~$\theta$:
\begin{equation}
  G_1(t)=\max_i\,r_i(t)>\theta .
  \label{eq:peak}
\end{equation}
At the opposite extreme (${k=n}$), averaging over all tokens compares sequence-level perplexities between $t_0$ and $t$:
\begin{equation}
  \begin{aligned}
    \PPL_t(y)&=\exp\Big(-\frac1n\sum_{i=1}^{n}\log p_\theta(y_i\mid X_t,y_{<i})\Big),\\
    G_n(t)&=\log\PPL_t(y)-\log\PPL_{t_0}(y),
  \end{aligned}
  \label{eq:mean}
\end{equation}
and thresholding $G_n$ at $\log\alpha$ recovers the perplexity-ratio trigger $\PPL_t(y)/\PPL_{t_0}(y)>\alpha$ of existing streaming VLMs (\cref{sec:supp-proofs}).
We refer to $G_1$ and $G_n$ as the \emph{max test} and the \emph{mean test}, respectively.

The mean test dilutes localized visual changes.
If a scene transition increases the surprisal of $m$ out of $n$ tokens by $\Delta$ while leaving the remaining $n-m$ tokens unchanged, then
\begin{equation}
  G_1=\Delta,\quad G_n=\frac{m}{n}\,\Delta .
  \label{eq:dilution}
\end{equation}
With both tests thresholded at $\theta$, the mean test therefore fires only if $\Delta>(n/m)\,\theta$, a bound that grows linearly with draft length $n$.
Lowering $\theta$ to catch small-span changes causes the mean test to fire whenever sentence-wide surprisal drifts upward during an ongoing action, producing redundant re-descriptions.
Visual change typically contradicts only a few tokens, such as an action verb or an object state.
The max test detects such sparse refutations without length dilution, and $\argmax_i r_i(t)$ points to the contradicted token.
Noise on the unchanged tokens raises the maximum only slowly: for sub-Gaussian fluctuations of scale $\sigma$, the maximum over $n$ tokens grows as $\sigma\sqrt{2\log n}$ (\cref{sec:supp-proofs}).
Anchoring $s_i^0$ at the generation step $t_0$ rather than at the previous step lets gradual changes accumulate across frames until they cross $\theta$, which keeps the refutation rate from growing in proportion to the sampling rate (\cref{sec:supp-rate}).

\subsection{Self-Speculative Regeneration}
\label{sec:spec}

When the max test refutes $y$ at step $t$, \method regenerates an updated draft $y'$ that matches greedy decoding under $X_t$.
Part of $y$ often remains valid under $X_t$, in particular the prefix before the contradicted token and recurring phrases that name entities or places.
Decoding $y'$ from scratch would recompute these tokens one serial pass at a time.

\method instead performs \emph{self-speculative regeneration}: it proposes continuations from its own history and accepts them in parallel, following speculative decoding~\cite{leviathan2023fast}.
Given the partially generated prefix $u$ and a proposed continuation $d=(d_1,\ldots,d_K)$ of length $K$, a single parallel forward pass over $[u;d]$ yields the target model's greedy predictions at all $K{+}1$ positions:
\begin{equation}
  \hat y_j=\argmax_w\,p_\theta(w\mid X_t,u,d_{<j}),\ \ j=1,\ldots,K{+}1.
  \label{eq:verify-pass}
\end{equation}
The prefix $u$ then advances by all matching proposal tokens plus one model-generated token:
\begin{equation}
  u\leftarrow[\,u;\,d_{1:a};\,\hat y_{a+1}\,],
  \label{eq:accept}
\end{equation}
where $a=\max\{j\le K:\ d_{1:j}=\hat y_{1:j}\}$ counts the accepted proposal tokens (with $a=0$ if $d_1\neq\hat y_1$).
Here $\hat y_{a+1}$ either corrects the first rejected proposal token ($a<K$) or appends an additional token when all $K$ proposed tokens are accepted ($a=K$).
Because every accepted token matches the target model's greedy choice conditioned on the exact prefix, the regenerated draft $y'$ is identical to standard greedy decoding under $X_t$ (\cref{sec:supp-proofs}).
Accepted proposals save serial passes, and a rejected proposal adds no extra pass.
The proposals change only how fast $y'$ is computed, not $y'$ itself or the decision $a_t$.

\paragraph{Proposals from the history.}
\method needs no draft model: it retrieves proposals from the request $w=[X_t;u]$, which contains the history $\cH_t$ and the partial draft $u$~\cite{saxena2023prompt}.
Before each pass, it locates the most recent earlier occurrence of the trailing $h$-gram of $w$:
\begin{equation}
  j^*=\max\big\{j<|w|:\ w_{j-h+1:j}=w_{|w|-h+1:|w|}\big\},
  \label{eq:lookup}
\end{equation}
decrementing $h\in\{4,3,2,1\}$ until a match is found, and proposes the subsequent $K$ tokens $d=w_{j^*+1:j^*+K}$.
On the GPU, the lookup takes about $0.05$\,ms, and a pass over $K{+}1$ positions costs about as much as one serial decoding step.

In a stream, the most valuable proposal is the refuted draft itself, the most recent draft in $\cH_t$.
Because the chat-template tokens that end the request also precede $y$ in $\cH_t$, the first lookup lands on the opening of $y$ and proposes its leading tokens.
The model accepts the unchanged prefix at up to $K$ tokens per pass and emits the new token at the first disagreement.
After the divergence, later passes keep reusing recurring phrases, such as names, attributes, and places, from the rest of $y$ and from earlier entries of the history.

\subsection{Agreement-Gated Revision}
\label{sec:revise}

Once the updated draft $y'$ is generated, its prefix overlap with the refuted draft $y$ indicates whether $y'$ refines the ongoing event or initiates a new one.
We measure prefix agreement by the normalized longest common prefix $\rho(y,y')=\LCP(y,y')/|y|$ over generated token IDs and set
\begin{equation}
  a_t=
  \begin{cases}
    \revise, & \rho(y,y')\ge\gamma,\\
    \commit, & \rho(y,y')<\gamma.
  \end{cases}
  \label{eq:agree}
\end{equation}
When $\rho(y,y')\ge\gamma$, the update preserves the opening subject or clause of $y$, indicating a refinement of the same event, and replaces the live draft in place (\revise).
When $\rho(y,y')<\gamma$, the update diverges near the beginning, indicating a transition to a new event, and opens a new entry once $y$ is committed (\commit).
\Cref{fig:method} shows both cases, at $v_4$ and $v_5$.

This rule bounds every update of the output: committed entries never change, and every revision keeps the opening of the live draft (\cref{sec:supp-proofs}).
The threshold $\gamma$ sets the granularity of the output: small values fold the incremental updates of an unfolding event into one evolving entry, and $\gamma>1$ disables revision and recovers write-once output.
After either decision, $y'$ becomes the live draft, with its reference surprisals recorded under $X_t$ by \cref{eq:birth}.

\subsection{Complete Execution Loop}
\label{sec:loop}

\begin{algorithm}[t]
\caption{\method step at observation $v_t$.}
\label{alg:livedraft}
\small
\begin{algorithmic}[1]
\Require VLM $p_\theta$, thresholds $\theta$ and $\gamma$, proposal length $K$
\State \textbf{state:} history $\cH$, output $\cY$ with live draft $y$, reference surprisals $s^0$
\State $\cH\gets\cH\oplus v_t$ \Comment{encode $v_t$ once}
\If{a live draft $y$ exists}
  \State $r_i \gets s_i(t) - s^0_i\ \ \forall i$ \Comment{one parallel pass}
  \If{$\max_i r_i\le\theta$}
    \State \Return \Comment{\hold}
  \EndIf
\EndIf
\State $y' \gets$ self-speculative greedy decoding under $X_t$ \Comment{\cref{eq:accept}}
\If{$y$ exists and $\LCP(y,y')/|y|\ge\gamma$}
  \State replace $y$ by $y'$ in $\cH$ and $\cY$ \Comment{\revise}
\Else
  \State commit $y$ if any; append $y'$ to $\cH$ and $\cY$ \Comment{\commit}
\EndIf
\State $y\gets y'$,\ \ $s^0\gets$ surprisals of $y'$ under $X_t$ \Comment{\cref{eq:birth}}
\end{algorithmic}
\end{algorithm}

\Cref{alg:livedraft} summarizes the complete per-frame execution loop.
At the first frame, where no live draft exists yet, the model generates one directly.
Existing write-once policies are special cases of \cref{alg:livedraft}: per-frame decoding sets $\theta=-\infty$, $\gamma>1$, and $K=0$, and perplexity-based trigger-then-decode replaces the max test with the mean test under $\gamma>1$ and $K=0$.

\subsection{Computational Cost}
\label{sec:cost}

Let $c_v$ denote the cost of encoding and prefilling one frame plus parallel draft verification, $c_d$ the cost of one serial decoding step, $\ell$ the mean draft length in tokens, $\lambda$ the refutation rate (regenerations per second of stream), and $\eta\in[0,1)$ the fraction of regenerated tokens supplied by accepted proposals.
The compute time per second of stream is
\begin{equation}
  C=f\,c_v+(1-\eta)\,\lambda\,\ell\,c_d .
  \label{eq:cost}
\end{equation}
Write-once trigger-then-decode corresponds to $\eta=0$, and per-frame decoding further sets $\lambda=f$, yielding $C=f\,(c_v+\ell c_d)$.
Because serial decoding ($\ell c_d\approx 0.9$\,s) is an order of magnitude slower than parallel verification ($c_v\approx 0.08$\,s, \cref{sec:supp-repro}), generation dominates total runtime whenever updates are frequent.
\method shrinks the decoding term along both factors: token-level verification suppresses redundant triggers to lower $\lambda$ at a given event coverage, and self-speculative regeneration raises $\eta$ by accepting reused spans in parallel.
Real-time operation requires $C\le 1$, which bounds the sustainable frame rate by $f_{\max}=[1-(1-\eta)\lambda\ell c_d]/c_v$.
Per-frame decoding saturates near $1$\,fps.
In \method, $\lambda$ grows far more slowly than $f$: at 4\,fps, $\lambda$ is only twice its value at 1\,fps, and \method still processes 6.9\,FPS (\cref{sec:supp-rate}).

\subsection{Application to Agents}
\label{sec:apps}

\Cref{alg:livedraft} applies unchanged to interactive agents (\cref{sec:supp-gui}).
For a GUI or game agent, the live draft is the pending action, which the agent keeps while new frames support it and regenerates when a frame refutes it.
Verification keeps stale actions from being executed while the agent watches a changing stream, and faster regeneration lets real-time agents act on fresher observations.

\section{Experiments}
\label{sec:exp}

\begin{figure*}[t]
  \centering
  \includegraphics[width=\textwidth]{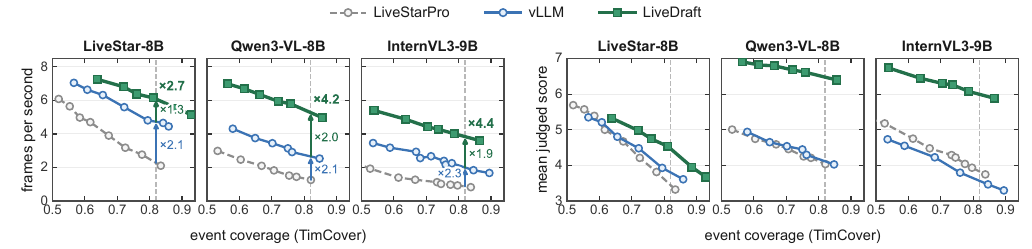}
  \vspace{-1.6em}
  \caption{\textbf{Inference speed and judged commentary quality versus event coverage on OmniStar-RNG.}
  Left: frames processed per second (FPS). Right: mean score over the five judged quality dimensions.
  LiveStarPro and vLLM run the same trigger-then-decode loop on two engines, and each marker is one threshold setting.
  At TimCover 0.82 (dashed line, \cref{tab:main}), the arrows split the speed-up of \method over LiveStarPro into the gain of the engine (blue) and the gain of the algorithm (green).}
  \label{fig:results}
\end{figure*}

\begin{table*}[t]
\caption{\textbf{Streaming commentary results on OmniStar-RNG at matched event coverage (TimCover 0.82).} Speed-ups in parentheses are relative to LiveStarPro.}
\label{tab:main}
\centering
\small
\setlength{\tabcolsep}{4.4pt}
\begin{tabular}{@{}llcccccccc@{}}
\toprule
\multirow{2}{*}[-1.8pt]{Model} & \multirow{2}{*}[-1.8pt]{System} & \multicolumn{2}{c}{Efficiency} & \multicolumn{2}{c}{Content $\uparrow$} & \multicolumn{3}{c}{Form $\uparrow$} & \multirow{2}{*}[-1.8pt]{TimRedun $\downarrow$} \\
\cmidrule(lr){3-4}\cmidrule(lr){5-6}\cmidrule(lr){7-9}
 & & FPS $\uparrow$ & Lag (s) $\downarrow$ & Accuracy & Completeness & Fluency & Conciseness & Consistency & \\
\midrule
LiveStar-8B & LiveStarPro & 2.27 {\footnotesize(1.0$\times$)} & 1.45 & 2.72 & 3.00 & 5.07 & 2.00 & 4.43 & 1.33 \\
 & vLLM & 4.73 {\footnotesize(2.1$\times$)} & 0.35 & 2.76 & 3.21 & 5.52 & 2.93 & 4.58 & 1.49 \\
 & \cellcolor{ldGreen!10}\method & \cellcolor{ldGreen!10}\textbf{6.08} {\footnotesize(2.7$\times$)} & \cellcolor{ldGreen!10}\textbf{0.31} & \cellcolor{ldGreen!10}\textbf{3.07} & \cellcolor{ldGreen!10}\textbf{3.30} & \cellcolor{ldGreen!10}\textbf{6.32} & \cellcolor{ldGreen!10}\textbf{4.22} & \cellcolor{ldGreen!10}\textbf{5.42} & \cellcolorR{ldGreen!10}\textbf{1.07} \\
\midrule
Qwen3-VL-8B & LiveStarPro & 1.26 {\footnotesize(1.0$\times$)} & 4.26 & 3.93 & 4.09 & 5.08 & 2.66 & 4.43 & 1.35 \\
 & vLLM & 2.66 {\footnotesize(2.1$\times$)} & 0.64 & 4.03 & 4.16 & 5.22 & 2.72 & 4.44 & 1.34 \\
 & \cellcolor{ldGreen!10}\method & \cellcolor{ldGreen!10}\textbf{5.27} {\footnotesize(4.2$\times$)} & \cellcolor{ldGreen!10}\textbf{0.32} & \cellcolor{ldGreen!10}\textbf{4.98} & \cellcolor{ldGreen!10}\textbf{4.56} & \cellcolor{ldGreen!10}\textbf{8.45} & \cellcolor{ldGreen!10}\textbf{6.77} & \cellcolor{ldGreen!10}\textbf{7.63} & \cellcolorR{ldGreen!10}\textbf{1.09} \\
\midrule
InternVL3-9B & LiveStarPro & 0.87 {\footnotesize(1.0$\times$)} & 11.5 & 3.92 & 3.93 & 4.71 & 2.50 & 4.06 & 1.79 \\
 & vLLM & 2.00 {\footnotesize(2.3$\times$)} & 0.78 & 3.72 & 3.68 & 4.29 & 2.30 & 3.84 & 1.83 \\
 & \cellcolor{ldGreen!10}\method & \cellcolor{ldGreen!10}\textbf{3.84} {\footnotesize(4.4$\times$)} & \cellcolor{ldGreen!10}\textbf{0.43} & \cellcolor{ldGreen!10}\textbf{4.70} & \cellcolor{ldGreen!10}\textbf{4.17} & \cellcolor{ldGreen!10}\textbf{8.07} & \cellcolor{ldGreen!10}\textbf{6.04} & \cellcolor{ldGreen!10}\textbf{6.99} & \cellcolorR{ldGreen!10}\textbf{1.12} \\
\bottomrule
\end{tabular}
\end{table*}

We evaluate \method across both streaming video commentary, where the live draft is an evolving scene description, and real-time interactive agents, where the live draft is a pending action.
After the setup (\cref{sec:setup-exp}), \cref{sec:main} shows that, at matched event coverage, \method is faster than trigger-then-decode and produces better commentary.
\Cref{sec:analysis} traces each gain to its component, and \cref{sec:transfer,sec:agents} show that the gains carry over to live sports commentary and to GUI and game agents.

\subsection{Experimental Setup}
\label{sec:setup-exp}

\paragraph{Benchmarks and metrics.}
OmniStar-RNG~\cite{yang2025livestar} is a real-time commentary benchmark of 200 test videos streamed at 1\,fps (4,418 frames in total) and annotated with 993 events.
Following its evaluation protocol, annotated timestamps partition each video into $N$ event segments.
With $n_i$ denoting the number of responses emitted within the $i$-th segment, event coverage and timing redundancy are defined as
\begin{equation}
  \begin{aligned}
    \text{TimCover}&=\frac{1}{N}\sum_{i=1}^{N}\mathbb{I}[n_i>0],\\
    \text{TimRedun}&=\frac{1}{N}\sum_{i=1}^{N}\lvert n_i-1\rvert,
  \end{aligned}
  \label{eq:timing}
\end{equation}
both averaged across videos.
TimCover measures the fraction of ground-truth events that receive at least one response, and TimRedun measures the average deviation from exactly one response per event, penalizing both missed events ($n_i=0$) and duplicate responses ($n_i>1$).
Every regeneration counts toward $n_i$, including those that revise the live draft in place.
At matched TimCover, a lower TimRedun therefore means fewer redundant updates.
GPT-5.4 mini~\cite{openai2026gpt54mini} scores the final commentary of each video against its ground-truth narration from 0 to 10 on five dimensions, following the rubrics of~\cite{yang2025livestar}.
\emph{Accuracy} and \emph{Completeness} assess content (factual correctness and coverage of details), and \emph{Fluency}, \emph{Conciseness}, and \emph{Consistency} assess form (natural transitions, absence of repetition, and uniform terminology, pronouns, and tense).
Processing speed is measured in frames per second (FPS) of model execution time (\cref{sec:supp-impl}).
Update lag is the mean time from the arrival of the frame that triggers a regeneration to the completion of the new draft, with frames arriving at 1\,fps (\cref{sec:supp-rate}).
LiveSports-3K~\cite{chen2025livecc} comprises 1,702 live sports events and evaluates each system by its pairwise win rate against the benchmark's GPT-4o reference commentary~\cite{hurst2024gpt4o}, judged by GPT-5.4 mini across both presentation orders.

\paragraph{Baselines and matched-coverage protocol.}
We compare \method against two trigger-then-decode baselines.
The first, \textbf{LiveStarPro}~\cite{yang2026livestarpro}, is the official streaming runtime of LiveStar~\cite{yang2025livestar} built on Hugging Face Transformers~\cite{wolf2020transformers}, which applies the mean test (\cref{eq:mean}) at every frame and decodes a new response from scratch whenever triggered.
The second, denoted \textbf{vLLM}, runs the same loop on vLLM~\cite{kwon2023efficient} with prefix caching, the engine of \method.
This baseline isolates the algorithmic gains of \method from those of the engine.
Every streaming controller trades event coverage against speed and quality through its trigger threshold, $\alpha$ for the mean test and $\theta$ for the max test.
We therefore sweep the trigger threshold of each system and compare all methods at matched TimCover via linear interpolation between adjacent operating points.
\Cref{tab:main} reports results at TimCover 0.82, the highest coverage reached by every system on all models.

\paragraph{Implementation details.}
We evaluate three VLM backbones on OmniStar-RNG: streaming-tuned LiveStar-8B~\cite{yang2025livestar} and two general-purpose models, Qwen3-VL-8B~\cite{bai2025qwen3vl} and InternVL3-9B~\cite{zhu2025internvl3}.
On LiveSports-3K, we further include Qwen3.5-9B~\cite{qwen2026qwen35}.
We implement \method on vLLM~\cite{kwon2023efficient} without modifying model weights (\cref{sec:supp-impl}).
All experiments run on GPUs with 16,896 CUDA cores, 132 streaming multiprocessors, and 80\,GB of HBM3 memory.
All systems decode greedily with at most 64 new tokens and a repetition penalty of 1.05.
\method uses ${k=1}$, ${K=4}$, ${h\le4}$, and ${\gamma=0.1}$ unless stated otherwise.

\subsection{Main Results}
\label{sec:main}

\paragraph{Inference speed.}
\method achieves the highest throughput across the entire coverage range on all three backbones (\cref{fig:results}, left).
At TimCover 0.82 (\cref{tab:main}), it runs 2.7$\times$, 4.2$\times$, and 4.4$\times$ faster than LiveStarPro on LiveStar-8B, Qwen3-VL-8B, and InternVL3-9B, respectively.
The arrows in \cref{fig:results} split this speed-up into two factors: moving trigger-then-decode to vLLM contributes 2.1--2.3$\times$, and \method contributes a further 1.3--2.0$\times$ on the same engine.
The algorithmic factor grows with event coverage, from 1.1--1.7$\times$ at TimCover 0.66 to 1.3--2.0$\times$ at 0.82, lifting the total speed-up from 1.7--3.7$\times$ to 2.7--4.4$\times$.
This trend follows from \cref{eq:cost}: every additional event that trigger-then-decode covers costs a full serial decoding pass.
\method instead suppresses redundant triggers with the max test and accepts reused spans in parallel.
At its highest coverage, TimCover 0.86--0.93, \method still processes 3.6--5.1\,FPS, more than either baseline achieves at TimCover 0.80.

\paragraph{Update lag.}
With frames arriving at 1\,fps, a new draft of \method is complete 0.31--0.43\,s after the frame that triggers it, against 0.35--0.78\,s for the vLLM baseline and 1.5--11.5\,s for LiveStarPro (\cref{tab:main}).
LiveStarPro decodes each update from scratch for 1.0--1.9\,s while later frames wait, and on InternVL3-9B, where it processes only 0.87 frames per second, the backlog grows over each video.

\paragraph{Commentary quality.}
\method also achieves the highest mean judged quality at every matched coverage level across all three backbones (\cref{fig:results}, right).
At TimCover 0.82, it leads both baselines in all five dimensions (\cref{tab:main}), raising the mean judged score over LiveStarPro by 1.0--2.4 points and lowering TimRedun by 19--39\% relative to the vLLM baseline.
A faster engine accelerates trigger-then-decode but does not close its quality gap to \method.
In form, the write-once baselines append a new line at every trigger and keep every intermediate or near-duplicate description, and their form degrades steeply as coverage grows.
On LiveStar-8B, the conciseness of LiveStarPro collapses from 4.7 at TimCover 0.66 to 2.0 at 0.82, while \method still scores 4.2 at 0.82, more than twice as high (\cref{sec:supp-results}).
In content, \method improves Accuracy and Completeness on all three models (\cref{tab:main}).

\subsection{Ablation Study}
\label{sec:analysis}

Each component of \method acts on a different quantity: token-level verification on the regeneration rate $\lambda$, self-speculative regeneration on the fraction $\eta$ of tokens taken from proposals, and agreement-gated revision on the output $\cY_t$.
\Cref{tab:ablation} starts from the vLLM baseline and adds the max test with self-speculative regeneration, then revision.

\begin{table}[t]
\caption{\textbf{Ablation on LiveStar-8B at TimCover 0.82.} Lines is the number of lines in the final commentary of a video.}
\label{tab:ablation}
\centering
\footnotesize
\setlength{\tabcolsep}{2.6pt}
\begin{tabular}{@{}lcccccc@{}}
\toprule
\multirow{2}{*}[-1.8pt]{Variant} & \multirow{2}{*}[-1.8pt]{Lines} & \multicolumn{2}{c}{Content $\uparrow$} & \multicolumn{3}{c}{Form $\uparrow$} \\
\cmidrule(lr){3-4}\cmidrule(lr){5-7}
 & & Acc. & Comp. & Flu. & Conc. & Cons. \\
\midrule
vLLM & 10.4 & 2.76 & 3.21 & 5.52 & 2.93 & 4.58 \\
\method w/o revision & 8.9 & 2.99 & 3.30 & 6.05 & 4.04 & 5.30 \\
\rowcolor{ldGreen!10}\cellcolorL{ldGreen!10}\method & 7.6 & 3.07 & 3.30 & 6.32 & 4.22 & \cellcolorR{ldGreen!10}5.42 \\
\bottomrule
\end{tabular}
\end{table}

\paragraph{Token-level verification.}
At TimCover 0.82, the max test triggers 13--24\% fewer regenerations than the mean test on vLLM and lowers TimRedun by 19--39\% (\cref{tab:main}).
The two reductions share a cause: the mean test fires when the surprisal of the whole sentence drifts upward while an action is still unfolding, producing redundant re-descriptions of the same event, whereas the max test fires only when new evidence contradicts a specific token.
On LiveStar-8B, \method without revision already leads the vLLM baseline in all five dimensions (\cref{tab:ablation}).
Averaging the two or four largest increases (${k=2,4}$) changes accuracy, conciseness, and TimRedun by at most 0.07 (\cref{sec:supp-results}).
With all thresholds fixed, raising the input rate from 1 to 4\,fps keeps the TimCover of \method at 0.81--0.83, while that of the mean test falls from 0.82 to 0.75.
\method also stays less redundant than the mean test and runs 1.9--2.1$\times$ faster at every rate.
Its updates appear within 0.37\,s of their frames, while those of the mean test lag 6.2\,s behind at 4\,fps (\cref{sec:supp-rate}).

\paragraph{Self-speculative regeneration.}
At TimCover 0.82, accepted proposals from $\cH_t$ supply 31\%, 18\%, and 30\% of all regenerated tokens on LiveStar-8B, Qwen3-VL-8B, and InternVL3-9B.
Because regeneration is exact, this share converts entirely into speed.
On LiveStar-8B, \method spends 30\% less generation time per frame than the vLLM baseline, combining 16\% fewer regenerations (lower $\lambda$) with 17\% less time per regeneration (higher $\eta$) in \cref{eq:cost}.

\paragraph{Agreement-gated revision.}
At $\gamma=0.1$, revision folds 14--25\% of regenerations into the live draft and shortens the commentary of a video from 9.4--12.4 lines with LiveStarPro to 7.1--7.6 lines at matched coverage.
Revision raises conciseness by 0.18--0.78 and consistency by 0.12--0.53 across backbones (\cref{tab:ablation}, \cref{sec:supp-results}).

\subsection{Live Sports Commentary}
\label{sec:transfer}

\begin{table}[t]
\caption{\textbf{Pairwise win rate (\%) and FPS on LiveSports-3K} at matched trigger counts (\cref{sec:supp-eval}).}
\label{tab:livesports}
\centering
\footnotesize
\setlength{\tabcolsep}{3.0pt}
\begin{tabular}{@{}lcccc@{}}
\toprule
System & Qwen3-VL & InternVL3 & LiveStar & Qwen3.5 \\
\midrule
\multicolumn{5}{@{}l}{\emph{Win rate (\%)} $\uparrow$} \\
vLLM & 42.10 & 30.88 & 16.39 & 38.45 \\
\method w/o revision & 45.71 & 31.96 & 18.39 & 43.95 \\
\rowcolor{ldGreen!10}\cellcolorL{ldGreen!10}\method ($\gamma=0.1$) & \textbf{46.06} & \textbf{35.93} & 17.66 & \cellcolorR{ldGreen!10}43.98 \\
\rowcolor{ldGreen!10}\cellcolorL{ldGreen!10}\method ($\gamma=0.2$) & 45.42 & 34.20 & \textbf{18.60} & \cellcolorR{ldGreen!10}43.77 \\
\rowcolor{ldGreen!10}\cellcolorL{ldGreen!10}\method ($\gamma=0.3$) & 45.33 & 33.90 & 18.57 & \cellcolorR{ldGreen!10}\textbf{44.48} \\
\midrule
\multicolumn{5}{@{}l}{\emph{FPS} $\uparrow$} \\
vLLM & 3.45 & 2.10 & 7.34 & 3.22 \\
\method w/o revision & 6.19 & 3.67 & 8.71 & 4.29 \\
\rowcolor{ldGreen!10}\cellcolorL{ldGreen!10}\method ($\gamma=0.1$) & \textbf{6.37} & \textbf{3.77} & \textbf{9.20} & \cellcolorR{ldGreen!10}\textbf{5.33} \\
\bottomrule
\end{tabular}
\end{table}

LiveSports-3K differs from OmniStar-RNG in domain, pace, and protocol: its judge compares two commentaries of the same event with no ground-truth narration.
\method raises the win rate of all four backbones over the vLLM baseline by 2.21 to 6.03 points and runs 1.3--1.9$\times$ faster (\cref{tab:livesports}, \cref{sec:supp-results}).
Revision improves both win rate (by up to 3.97 points on InternVL3-9B) and FPS over \method w/o revision, as replacing superseded lines in $\cH_t$ keeps the context shorter; backbones with longer drafts peak at $\gamma=0.1$, and more concise ones at $\gamma=0.2\text{--}0.3$.

\subsection{Streaming Agents}
\label{sec:agents}

We further evaluate \method on interactive GUI and real-time game agents (\cref{sec:apps}).
In both benchmarks, the environment keeps evolving while the model decides, and a faster decision acts on a fresher observation.

\begin{table}[t]
\caption{\textbf{GUI agent performance on LivingScreen} (499 tasks, reasoning disabled, mean $\pm$ std over three runs).}
\label{tab:gui}
\centering
\footnotesize
\setlength{\tabcolsep}{3.2pt}
\begin{tabular}{@{}llccc@{}}
\toprule
Model & Harness & \makecell{Success\\(\%)} & \makecell{Inference per\\task (s) $\downarrow$} & \makecell{Time per\\task (s) $\downarrow$} \\
\midrule
Qwen3-VL-8B & native & 33.00{\scriptsize$\pm$0.64} & 7.11{\scriptsize$\pm$0.40} & 27.01{\scriptsize$\pm$1.32} \\
 & \cellcolor{ldGreen!10}\method & \cellcolor{ldGreen!10}32.13{\scriptsize$\pm$0.93} & \cellcolor{ldGreen!10}\textbf{3.69}{\scriptsize$\pm$0.57} & \cellcolorR{ldGreen!10}\textbf{17.08}{\scriptsize$\pm$1.53} \\
\midrule
InternVL3-9B & native & 9.89{\scriptsize$\pm$0.42} & 16.68{\scriptsize$\pm$0.61} & 39.63{\scriptsize$\pm$3.25} \\
 & \cellcolor{ldGreen!10}\method & \cellcolor{ldGreen!10}10.15{\scriptsize$\pm$0.31} & \cellcolor{ldGreen!10}\textbf{7.32}{\scriptsize$\pm$0.28} & \cellcolorR{ldGreen!10}\textbf{29.68}{\scriptsize$\pm$3.91} \\
\bottomrule
\end{tabular}
\end{table}

\begin{table}[t]
\caption{\textbf{Real-time game agent results on GameWorld} (153 tasks across 33 games, generalist interface, reasoning disabled).}
\label{tab:game}
\centering
\footnotesize
\setlength{\tabcolsep}{3.2pt}
\begin{tabular}{@{}llcccc@{}}
\toprule
Model & Harness & \makecell{Success\\(\%)} & \makecell{Progress\\(\%)} & FPS $\uparrow$ & \makecell{Time per\\task (s) $\downarrow$} \\
\midrule
Qwen3-VL-32B & native & 15.69 & 34.87 & 0.81 & 428.0 \\
 & \cellcolor{ldGreen!10}\method & \cellcolor{ldGreen!10}\textbf{18.30} & \cellcolor{ldGreen!10}\textbf{36.45} & \cellcolor{ldGreen!10}\textbf{1.51} & \cellcolorR{ldGreen!10}\textbf{380.7} \\
\midrule
Qwen3.5-9B & native & 15.03 & 34.91 & 1.36 & 264.0 \\
 & \cellcolor{ldGreen!10}\method & \cellcolor{ldGreen!10}\textbf{16.99} & \cellcolor{ldGreen!10}\textbf{36.48} & \cellcolor{ldGreen!10}\textbf{2.53} & \cellcolorR{ldGreen!10}\textbf{242.4} \\
\bottomrule
\end{tabular}
\end{table}

\paragraph{GUI agents on LivingScreen.}
LivingScreen~\cite{yao2026livingscreen} evaluates GUI agents across 499 tasks on a simulated short-video platform where videos keep playing while the agent decides (\cref{sec:supp-gui}).
We compare the benchmark's native harness against \method on Qwen3-VL-8B and InternVL3-9B.
While a video plays, \method holds the pending action as long as each new frame supports it and regenerates the action only when a frame refutes it, and all other steps run as in the native harness.
Inference time counts only model execution, and task time is the full wall-clock duration.
At comparable task success, \method cuts per-task inference time by 48\% on Qwen3-VL-8B and by 56\% on InternVL3-9B, and end-to-end task time by 37\% and 25\% (\cref{tab:gui}).

\paragraph{Game agents on GameWorld.}
GameWorld~\cite{ouyang2026gameworld} evaluates multimodal agents across 153 real-time tasks in 33 games whose state evolves continuously without waiting for agent input (\cref{sec:supp-game}).
Using the benchmark's generalist-agent interface and default prompts, we replace only the inference harness with \method for Qwen3-VL-32B~\cite{bai2025qwen3vl} and Qwen3.5-9B.
FPS counts the frames the agent observes per second of wall-clock time.
\method raises the interaction frame rate of both agents by 1.86$\times$, which translates into 2.0 to 2.6 points higher task success and higher goal progress (\cref{tab:game}).
Qwen3-VL-32B, the slowest agent natively at 0.81\,FPS, gains the most and reaches 18.30\% success at 1.51\,FPS.\looseness=-1

\section{Conclusion}
\label{sec:conclusion}

We presented \method, a training-free inference framework that reformulates streaming vision-language inference as speculative revision.
\method verifies a live draft against every observation in one parallel pass, regenerates it only on refutation, and revises it in place when the regenerated draft continues the same event.
At matched event coverage, it runs 2.7--4.4$\times$ faster than LiveStarPro~\cite{yang2026livestarpro} and produces commentary of higher judged quality.
It also cuts the inference time of GUI agents by 48--56\% and raises the interaction frame rate of game agents by 1.86$\times$.
More broadly, streaming systems need not write once: they can verify every observation in parallel and decode serially only when an observation refutes their output.
This principle complements full-duplex interaction, in which a model keeps perceiving while it responds.
\method currently queues new frames while it regenerates a draft, so verifying them during regeneration is a natural next step toward full-duplex operation.
Other directions are real-time evaluation at higher frame rates~\cite{vasu2026vsasbench} and drafting with a smaller model of the same family~\cite{leviathan2023fast} to reach the quality of a larger model at lower cost.

{
    \small
    \bibliographystyle{ieeenat_fullname}
    \bibliography{main}
}

\clearpage
\maketitlesupplementary

\appendix
\setcounter{figure}{0}
\setcounter{table}{0}
\setcounter{equation}{0}
\renewcommand{\thefigure}{S\arabic{figure}}
\renewcommand{\thetable}{S\arabic{table}}
\renewcommand{\theequation}{S\arabic{equation}}
\renewcommand{\theHfigure}{S\arabic{figure}}
\renewcommand{\theHtable}{S\arabic{table}}
\renewcommand{\theHequation}{S\arabic{equation}}

\noindent This supplementary material covers the derivations for \cref{sec:method} (\cref{sec:supp-proofs}), baseline runtime profiling (\cref{sec:supp-repro}), system implementation details (\cref{sec:supp-impl}), and the task prompt (\cref{sec:supp-prompt}).
It also details the evaluation protocol (\cref{sec:supp-eval}), additional commentary results (\cref{sec:supp-results}), sampling-rate scaling and update lag (\cref{sec:supp-rate}), and the GUI- and game-agent benchmarks (\cref{sec:supp-gui,sec:supp-game}).

\section{Mathematical Derivations}
\label{sec:supp-proofs}

\paragraph{Notation.}
For a live draft $y=(y_1,\ldots,y_n)$ generated at step $t_0$ and evaluated at step $t>t_0$, let $s_i(t)=-\log p_\theta(y_i\mid X_t,y_{<i})$, so that the reference surprisal is $s_i^0=s_i(t_0)$ and the surprisal increase is $r_i(t)=s_i(t)-s_i(t_0)$.
Special tokens, such as chat-template delimiters and end-of-turn markers, are excluded from all verification statistics.

\paragraph{Equivalence of the mean test and perplexity ratio.}
Because $\log\PPL_t(y)=\frac1n\sum_{i=1}^n s_i(t)$, taking logarithms turns the perplexity-ratio rule $\PPL_t(y)>\alpha\,\PPL_{t_0}(y)$ into
\begin{equation}
  \frac1n\sum_{i=1}^n s_i(t)-\frac1n\sum_{i=1}^n s_i(t_0)>\log\alpha,
\end{equation}
which is $G_n(t)>\log\alpha$ in \cref{eq:mean}.

\paragraph{Length dilution of sparse signals.}
Suppose a visual change between $t_0$ and $t$ increases the surprisal of $m=|S|$ tokens in a subset $S=\{i:\Delta_i>0\}$ by $\Delta_i>0$, leaving the remaining $n-m$ tokens unchanged ($\Delta_i=0$).
Then $G_1=\max_{i\in S}\Delta_i$ and $G_n=\frac1n\sum_{i\in S}\Delta_i\le\frac{m}{n}\,G_1$.
Under a shared threshold $\theta$, the mean test triggers only when $G_1>\frac{n}{m}\theta$, while the max test triggers as soon as $G_1>\theta$.
For a uniform shift $\Delta_i=\Delta$ across all $n$ tokens, $G_1=G_n=\Delta$ and the two tests coincide.
For equal increases $\Delta_i=\Delta$ on $S$, the top-$k$ average satisfies $G_k=\Delta\min(m,k)/k$, which dilutes the signal by $k/m$ rather than $n/m$ whenever $k\ge m$.

Let $Z_1,\ldots,Z_n$ be zero-mean $\sigma$-sub-Gaussian fluctuations of $r_i(t)$ on unchanged tokens, with $\mathbb{E}[e^{\beta Z_i}]\le e^{\beta^2\sigma^2/2}$ for all $\beta>0$.
By Jensen's inequality and $\max_i e^{\beta Z_i}\le\sum_{i=1}^n e^{\beta Z_i}$,
\begin{equation}
  \exp\bigl(\beta\,\mathbb{E}[\max_i Z_i]\bigr)
  \le \sum_{i=1}^n \mathbb{E}[e^{\beta Z_i}]
  \le n\,e^{\beta^2\sigma^2/2}.
\end{equation}
Taking logarithms and setting $\beta=\sqrt{2\log n}/\sigma$ yields $\mathbb{E}[\max_i Z_i]\le\sigma\sqrt{2\log n}$.
The noise floor of $G_1$ thus grows only as $\sqrt{\log n}$, while the dilution of the mean grows linearly with $n$, matching the classical advantage of maximum statistics for sparse signals~\cite{donoho2004higher}.

\paragraph{Losslessness of self-speculative regeneration.}
Let $g=(g_1,g_2,\ldots)$ denote the sequence produced by standard serial greedy decoding of $p_\theta(\cdot\mid X_t)$ with the same logits processors and stopping criteria.
Assume that the partially generated prefix satisfies $u=g_{1:|u|}$ prior to a pass with proposal $d=(d_1,\ldots,d_K)$, which computes $\hat y_j$ via \cref{eq:verify-pass}.
For every accepted position $j\le a$, $d_{1:j}=\hat y_{1:j}$, so by induction on $j$, $d_j=\hat y_j=g_{|u|+j}$.
The subsequent token $\hat y_{a+1}$ (a correction token if $a<K$ or a bonus token if $a=K$) is evaluated on the prefix $[u;d_{1:a}]=g_{1:|u|+a}$ and therefore equals $g_{|u|+a+1}$.
By induction across passes, the regenerated draft $y'$ is identical to $g$, and an accepted end-of-sequence token terminates both executions at the same position.
KV-cache entries for rejected proposal tokens beyond $a$ are discarded after each pass.

\paragraph{Invariance of revision decisions to the proposer.}
Let $y$ be the refuted draft and $y'=g$ be its regenerated update under $X_t$.
Because $y'$ is uniquely determined by $X_t$ under greedy decoding, the normalized prefix agreement $\rho(y,y')=\LCP(y,y')/|y|$ in \cref{eq:agree}, and hence the decision $a_t\in\{\revise,\commit\}$, is invariant to the choice of speculative proposer.
The proposer affects only the number of forward passes needed to compute $y'$.

\paragraph{Bounded revision.}
For a live draft $y$ and update $y'$ with common prefix length $L=\LCP(y,y')$, executing \revise requires $L\ge\gamma|y|$.
Because $L$ is an integer, each in-place revision preserves at least $\lceil\gamma|y|\rceil$ leading tokens and replaces at most $(1-\gamma)|y|$ trailing tokens of $y$.
Committed entries are never modified.
After the initial draft, $U$ triggered updates containing $R$ in-place revisions produce $1+U-R$ entries in the output $\cY_t$, and the history $\cH_t$ holds the same text entries interleaved with the observations.

\paragraph{Token accounting.}
For a regeneration of $N$ tokens, let $B$ be the tokens emitted before the speculative loop (the initial prefill token), $A$ the tokens from accepted proposal positions, and $M$ the number of speculative passes.
Each pass except possibly the last emits one correction or bonus token alongside its accepted proposals, so $N=B+A+M-\delta$, where $\delta\in\{0,1\}$ indicates whether the final pass stops on an accepted proposal token.
A regeneration therefore takes $B+M=(1-\eta)N+\delta$ forward passes, with the accepted fraction $\eta=A/N$ reported in \cref{sec:analysis} and used in \cref{eq:cost}.

\section{Baseline Runtime Profiling}
\label{sec:supp-repro}

We profile the official LiveStarPro runtime~\cite{yang2025livestar,yang2026livestarpro} with LiveStar-8B on OmniStar-RNG.
A silent frame (verification only) takes about $0.08$\,s end-to-end, and a triggered frame takes $13\text{--}23\times$ as long because of serial decoding.
Within a triggered step, context prefilling takes about $25$\,ms and serial decoding $0.90\text{--}0.97$\,s across operating points.
These timings give $c_v\approx 0.08$\,s and $\ell c_d\approx 0.9$\,s in \cref{eq:cost}.

\section{System Implementation Details}
\label{sec:supp-impl}

\paragraph{Reference scoring layout.}
Each verification pass scores the live draft placed directly after the most recent video frame.
Following~\cite{yang2025livestar}, the reference surprisals $s^0$ of a newly generated draft are evaluated under the same positional layout and remain fixed until the draft is refuted and replaced.

\paragraph{Revision rule.}
The prefix agreement $\rho(y,y')$ in \cref{eq:agree} is computed over the raw generated token IDs of $y$ and $y'$.
If $\rho(y,y')\ge\gamma$, \revise overwrites $y$ with $y'$ in both $\cY_t$ and $\cH_t$, keeping its start time $t_\text{start}$ and updating $t_\text{end}=t$.
If $\rho(y,y')<\gamma$, \commit finalizes $y$ and appends $y'$ as a new entry with $t_\text{start}=t_\text{end}=t$.

\paragraph{Serving configuration.}
All vLLM runs serve a single active stream per instance with automatic prefix caching enabled.
Verification reads prompt log-probabilities, self-speculative regeneration uses the GPU n-gram proposer over the request $w=[X_t;u]$, and a streaming controller maintains $\cY_t$ and selects $a_t$.
Processing FPS equals the number of video frames divided by total model execution time, excluding startup and warm-up.

\section{Task Prompt}
\label{sec:supp-prompt}

For streaming commentary on Qwen3-VL-8B, InternVL3-9B, and Qwen3.5-9B, the baselines use their native prompts and \method uses the task prompt below.
Streaming-tuned LiveStar-8B retains its native prompt.

\begin{quote}\small\itshape
You are an expert in real-time streaming video description. I will provide video frames sequentially, and you need to comprehend each frame's content in real-time while dynamically generating concise descriptions. Use transitional phrases to maintain textual coherence and avoid repeating already described content. Each description must be exactly one concise sentence about what is happening in the current frame. Use subject-verb-object word order and retain the key visible details, including relevant objects and interactions.
\end{quote}

\section{Evaluation Protocol Details}
\label{sec:supp-eval}

\paragraph{LLM judge and five-dimension rubric.}
On OmniStar-RNG, GPT-5.4 mini~\cite{openai2026gpt54mini} evaluates the complete commentary of each video against the ground-truth narration on five 0--10 dimensions following the rubrics of~\cite{yang2025livestar}:
\begin{itemize}[leftmargin=*,itemsep=1pt,topsep=2pt]
  \item \textbf{Semantic Accuracy} (Content): factual agreement with the ground-truth video events without hallucination.
  \item \textbf{Information Completeness} (Content): coverage of key entities, actions, and visual details in the ground truth.
  \item \textbf{Language Fluency} (Form): natural sentence structure and smooth transitions across consecutive lines.
  \item \textbf{Writing Conciseness} (Form): brevity and absence of redundant or repetitive phrasing.
  \item \textbf{Semantic Consistency} (Form): uniformity of terminology, entity references, pronouns, and tense across the commentary.
\end{itemize}

\paragraph{Threshold sweeps and matched-coverage interpolation.}
To compare policies at identical response coverage, we sweep the trigger threshold of each method across 6--10 operating points on each backbone:
\begin{itemize}[leftmargin=*,itemsep=1pt,topsep=2pt]
  \item \textbf{LiveStar-8B}: $\theta\in\{0.69,\allowbreak 0.89,\allowbreak 1.06,\allowbreak 1.18,\allowbreak 1.31,\allowbreak 1.57\}$ for the max test and $\alpha\in[1.03, 1.12]$ for the mean test.
  \item \textbf{Qwen3-VL-8B}: $\theta\in\{10.99,\allowbreak 12.66,\allowbreak 13.55,\allowbreak 14.45,\allowbreak 15.34,\allowbreak 16.37\}$ for the max test and $\alpha\in[1.28, 1.45]$ for the mean test.
  \item \textbf{InternVL3-9B}: $\theta\in\{2.34,\allowbreak 3.13,\allowbreak 3.47,\allowbreak 3.81,\allowbreak 4.53,\allowbreak 5.69\}$ for the max test and $\alpha\in[1.04, 1.15]$ for the mean test.
\end{itemize}
Metrics at target coverage levels (such as TimCover 0.82 in \cref{tab:main} and TimCover 0.78 in \cref{tab:gate}) are obtained by linear interpolation between the two adjacent measured operating points.

\paragraph{Timestamp conventions for revised lines.}
Timing metrics (TimCover and TimRedun) are computed from the regeneration timestamps, and the LLM judge scores the final commentary $\cY_T$.

\paragraph{LiveSports-3K protocol.}
On LiveSports-3K~\cite{chen2025livecc}, each system's commentary on all 1,702 events is compared with the benchmark's GPT-4o reference commentary~\cite{hurst2024gpt4o}.
To control for positional bias, GPT-5.4 mini judges each event twice with swapped presentation orders, and we report the mean win rate across all 3,404 comparisons.
In \cref{tab:livesports} and \cref{tab:supp-livesports}, $\theta$ is tuned so that each \method configuration matches the trigger count of the vLLM baseline.
Proposal length is set to $K=8$ on Qwen3-VL-8B, InternVL3-9B, and LiveStar-8B, and $K=4$ on Qwen3.5-9B.

\section{Additional Commentary Results}
\label{sec:supp-results}

\begin{figure*}[t]
  \centering
  \includegraphics[width=\textwidth]{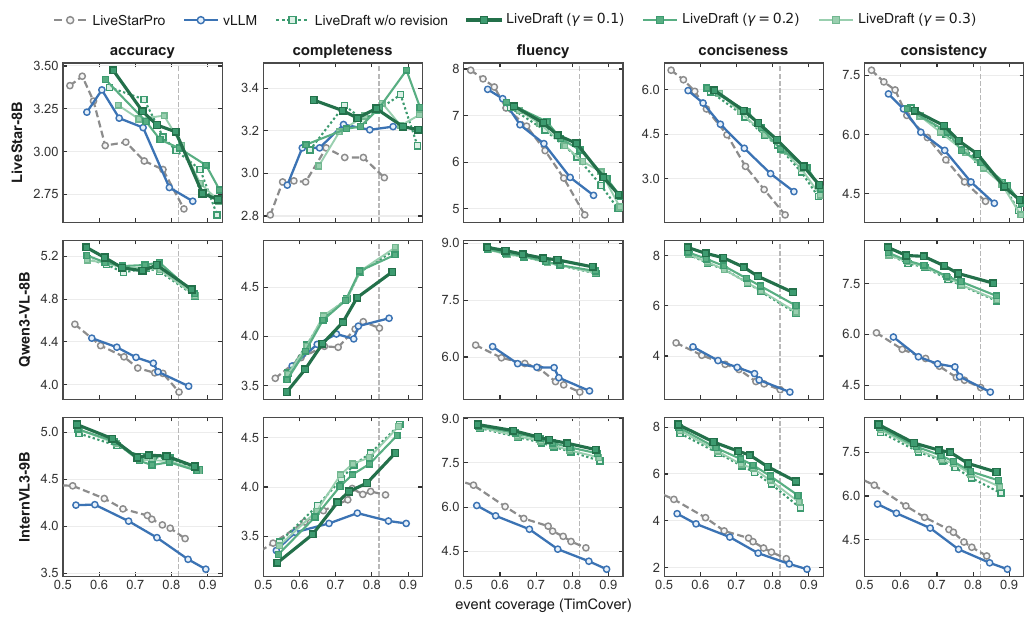}
  \vspace{-1.6em}
  \caption{\textbf{The five judged quality dimensions versus event coverage on OmniStar-RNG}, comparing LiveStarPro, vLLM, \method without revision, and \method with $\gamma\in\{0.1,0.2,0.3\}$. \Cref{tab:main} is interpolated at the dashed line (TimCover 0.82).}
  \label{fig:supp-quality}
\end{figure*}

\begin{table}[t]
\caption{\textbf{Throughput (FPS) and output length (words per event) on LiveSports-3K across revision thresholds}, complementing \cref{tab:livesports}.}
\label{tab:supp-livesports}
\centering
\footnotesize
\setlength{\tabcolsep}{3.0pt}
\begin{tabular}{@{}lcccc@{}}
\toprule
System & Qwen3-VL & InternVL3 & LiveStar & Qwen3.5 \\
\midrule
\multicolumn{5}{@{}l}{\emph{FPS} $\uparrow$} \\
vLLM & 3.45 & 2.10 & 7.34 & 3.22 \\
\method w/o revision & 6.19 & 3.67 & 8.71 & 4.29 \\
\rowcolor{ldGreen!10}\cellcolorL{ldGreen!10}\method ($\gamma=0.1$) & 6.37 & 3.77 & 9.20 & \cellcolorR{ldGreen!10}\textbf{5.33} \\
\rowcolor{ldGreen!10}\cellcolorL{ldGreen!10}\method ($\gamma=0.2$) & 6.48 & 3.79 & 9.33 & \cellcolorR{ldGreen!10}5.27 \\
\rowcolor{ldGreen!10}\cellcolorL{ldGreen!10}\method ($\gamma=0.3$) & \textbf{6.52} & \textbf{3.82} & \textbf{9.40} & \cellcolorR{ldGreen!10}5.25 \\
\midrule
\multicolumn{5}{@{}l}{\emph{Words per event}} \\
vLLM & 497.5 & 698.3 & 274.3 & 384.9 \\
\method w/o revision & 212.1 & 346.6 & 294.1 & 118.0 \\
\method ($\gamma=0.1$) & 179.7 & 233.3 & 223.7 & 97.1 \\
\method ($\gamma=0.2$) & 208.7 & 305.5 & 247.8 & 111.1 \\
\method ($\gamma=0.3$) & 212.2 & 327.7 & 263.3 & 116.4 \\
\bottomrule
\end{tabular}
\end{table}

\paragraph{Dimension-wise quality curves.}
\Cref{fig:supp-quality} plots all five judged dimensions across the coverage sweep on LiveStar-8B, Qwen3-VL-8B, and InternVL3-9B.
At TimCover 0.82, revision at $\gamma=0.1$ raises Writing Conciseness by $0.18\text{--}0.78$ and Semantic Consistency by $0.12\text{--}0.53$ over \method without revision.

\paragraph{Revision thresholds on LiveSports-3K.}
\Cref{tab:supp-livesports} reports throughput (FPS) and output length (words per event) across $\gamma\in\{0.1,0.2,0.3\}$ on LiveSports-3K.
All three revision thresholds run faster than \method without revision, at $1.3\text{--}1.9\times$ the FPS of the vLLM baseline.

\begin{table}[t]
\caption{\textbf{Comparison of sparse verification statistics} on Qwen3-VL-8B at TimCover 0.78 without revision.}
\label{tab:gate}
\centering
\small
\setlength{\tabcolsep}{4pt}
\begin{tabular}{@{}lccc@{}}
\toprule
Statistic & Accuracy $\uparrow$ & Concise. $\uparrow$ & TimRedun $\downarrow$ \\
\midrule
top-4 & 4.73 & 6.45 & 1.00 \\
top-2 & 4.84 & 6.37 & 0.96 \\
\rowcolor{ldGreen!10}\cellcolorL{ldGreen!10}max ($k{=}1$) & 4.79 & 6.41 & \cellcolorR{ldGreen!10}1.03 \\
\bottomrule
\end{tabular}
\end{table}

\paragraph{Verification statistic.}
\Cref{tab:gate} compares the max test with the top-2 and top-4 averages on Qwen3-VL-8B.
Averaging the two or four largest increases changes accuracy, conciseness, and TimRedun by at most $0.07$, so \method keeps the simpler max.

\section{Sampling Rate and Update Lag}
\label{sec:supp-rate}

Anchoring the reference surprisal at generation time (\cref{sec:verify}) lets gradual change accumulate until it refutes the draft, keeping the regeneration rate $\lambda$ from scaling in proportion to the input rate $f$ (\cref{sec:cost}).
\Cref{tab:supp-rate} streams OmniStar-RNG at 1, 2, and 4\,fps on Qwen3-VL-8B with fixed thresholds and compares the vLLM baseline (mean test) against \method.
As the input rate quadruples from 1 to 4\,fps, $\lambda$ of \method doubles from 0.38 to 0.77 and its TimCover stays at 0.81--0.83.
Over the same range, the mean test's TimCover drops from 0.82 to 0.75.
\method also maintains lower TimRedun at every rate, and its throughput increases from 5.32 to 6.92\,FPS as a larger fraction of frames needs only verification.
At 4\,fps, the mean test runs at 3.59\,FPS, below the input rate, so frames queue up.
Its update lag grows to 6.2\,s on average (15.2\,s at the 90th percentile), compared with 0.37\,s for \method.

\paragraph{Update lag at TimCover 0.82.}
For the 1\,fps update lag in \cref{tab:main}, all three systems receive frames at their timestamps through a first-in-first-out queue with no frame dropping, encode each frame upon arrival, and record when each regeneration completes.
The reported lag is averaged over all drafts.
For LiveStarPro, we time the two operating points bracketing TimCover 0.82 on each backbone under this protocol and linearly interpolate at TimCover 0.82.
Across LiveStar-8B, Qwen3-VL-8B, and InternVL3-9B, each LiveStarPro regeneration spends 0.98, 1.49, and 1.88\,s in serial decoding, yielding update lags of 1.45, 4.26, and 11.5\,s.

\begin{table}[t]
\caption{\textbf{Sampling-rate scaling} on OmniStar-RNG with Qwen3-VL-8B and all thresholds fixed. vLLM uses the mean test, and $\lambda$ counts regenerations per second of stream. Frames are released at their timestamps, and lag is the mean time from the arrival of the frame that triggers a regeneration to the completion of the new draft. The 1 and 2\,fps streams are subsampled from the 4\,fps frames.}
\label{tab:supp-rate}
\centering
\footnotesize
\setlength{\tabcolsep}{2.6pt}
\begin{tabular}{@{}llccccc@{}}
\toprule
System & Input rate & $\lambda$ & TimCover $\uparrow$ & TimRedun $\downarrow$ & FPS $\uparrow$ & Lag (s) $\downarrow$ \\
\midrule
vLLM & 1\,fps & 0.44 & 0.82 & 1.41 & 2.55 & 0.65 \\
 & 2\,fps & 0.66 & 0.79 & 1.98 & 2.96 & 1.30 \\
 & 4\,fps & 0.90 & 0.75 & 2.58 & 3.59 & 6.25 \\
\midrule
\method & 1\,fps & 0.38 & 0.83 & 1.13 & 5.32 & 0.30 \\
 & 2\,fps & 0.58 & 0.81 & 1.61 & 5.96 & 0.30 \\
 & 4\,fps & 0.77 & 0.82 & 2.10 & 6.92 & 0.37 \\
\bottomrule
\end{tabular}
\end{table}

\section{GUI-Agent Evaluation Details}
\label{sec:supp-gui}

\paragraph{Benchmark.}
LivingScreen~\cite{yao2026livingscreen} evaluates GUI agents in a browser-based short-video environment where videos continue playing between agent actions.
The benchmark comprises 499 tasks over 1,528 videos spanning single GUI operations, cross-source information gathering, and closed-loop interactions.
At each step, the agent may click, swipe, type, press keys, wait, watch, answer, or finish; a task succeeds if the final platform state matches the ground truth or if the selected multiple-choice answer is correct.

\paragraph{Protocol.}
We evaluate Qwen3-VL-8B and InternVL3-9B under the native LivingScreen harness and under \method, with reasoning disabled in both.
During video-watching phases, \method executes \cref{alg:livedraft}: at each frame, it verifies whether the pending action remains valid and updates it via self-speculative regeneration only when refuted.
All non-video steps use the native harness.
Inference time per task measures model execution latency from request arrival to action emission (excluding environment waiting).
Total time per task measures end-to-end wall-clock duration from task start to completion, and both are averaged across all 499 tasks over three independent runs (\cref{tab:gui}).

\section{Game-Agent Evaluation Details}
\label{sec:supp-game}

\paragraph{Benchmark.}
GameWorld~\cite{ouyang2026gameworld} evaluates multimodal agents across interactive games with programmatic rewards.
We run its real-time mode, where the environment keeps running while the model generates actions, with the official 400-step episode limit.
Evaluation covers all single-agent real-time games whose state evolves while the agent is idle (153 tasks across 33 games), using the benchmark's Generalist Agent (GA) interface and default system and task prompts.

\paragraph{Protocol.}
Both the native harness and \method run with reasoning disabled to meet real-time latency constraints and keep a sliding window of the 3 most recent frames (including the current frame).
\method replaces only the inference harness: at each frame, it verifies the pending move against the new observation and runs self-speculative regeneration only when refuted, with $\theta=0.5$ for Qwen3-VL-32B and $\theta=1.0$ for Qwen3.5-9B.
In \cref{tab:game}, success rate is the percentage of completed tasks and progress is the mean goal completion ratio across all 153 tasks, including partial progress on failed episodes.
FPS is total observed frames divided by total episode wall-clock time, and time per task is the mean episode duration.

\end{document}